\documentclass[11pt]{article}

\usepackage[
final
]{acl}

\usepackage{fancyvrb}
\usepackage{fvextra} 
\usepackage{subcaption}
\usepackage[nopatch=footnote]{microtype}
\usepackage{xcolor} 
\usepackage{todonotes}
\usepackage{amssymb} 
\usepackage{enumitem}
\usepackage{graphicx}
\usepackage{booktabs}
\usepackage{tabularx}
\usepackage{setspace}
\usepackage{float}
\newlist{todolist}{itemize}{2}
\setlist[todolist]{label=$\square$, leftmargin=*}

\usepackage[english,bidi=default]{babel} 
\babelprovide[import]{greek}
\ifdefined\XeTeXrevision
  \babelfont{rm}[
    BoldFont = TeXGyreTermesX-Bold.otf,
    ItalicFont = TeXGyreTermesX-Italic.otf,
    BoldItalicFont = TeXGyreTermesX-BoldItalic.otf
  ]{TeXGyreTermesX-Regular.otf}
  \babelfont[greek]{rm}[
    BoldFont = FreeSerifBold.otf,
    ItalicFont = FreeSerifItalic.otf,
    BoldItalicFont = FreeSerifBoldItalic.otf
  ]{FreeSerif.otf}
\else
  \usepackage[T1]{fontenc}
  \usepackage{lmodern}
\fi

\title{Archaeo-NER-Greek: A Dataset and Benchmark for Entity Extraction in Archaeological Texts}

\author{Stavroula Alexandropoulou \\
  National and Kapodistrian \\
  University of Athens \\ 
  \texttt{stalexa@arch.uoa.gr} \\\And
  Prokopis Prokopidis \\
  Institute for Language and Speech Processing\\ Athena Research Center \\
  \texttt{prokopis@athenarc.gr} \\}

\begin{document}

\maketitle
\begin{abstract}

\selectlanguage{english}

We present Archaeo-NER-Greek, the first manually annotated Named Entity Recognition (NER) dataset and benchmark for archaeological texts in Modern Greek, intended to support information extraction and search over archaeological literature. The corpus comprises 1,464 sentences (5,126 entities) from 99 publications, reports, and catalogue descriptions, annotated with eight domain-specific categories (e.g., \textsc{Artefact}, \textsc{Context}, \textsc{Period}); double annotation of 195 sentences yields 0.89 micro-$F_1$ agreement. We benchmark eight open-weight Large Language Models (LLMs) under zero- and few-shot prompting against four supervised architectures: GreekBERT, SpanMarker, GLiNER2, and LoRA-adapted Qwen 3 8B. Under mention-level exact match, the supervised models reach 0.75--0.78 micro-$F_1$ (SpanMarker 0.78, GLiNER2 0.77), outperforming all evaluated LLMs ($\le 0.66$). The dataset and code for reproducibility are released as open resources.

\end{abstract}

\section{Introduction}

Greek archaeology is characterised by a long-standing and highly productive research tradition. More than 100 landscape survey projects have been conducted in Greece over the last twenty-five years, making the country one of the most intensively studied archaeological regions in Europe \citep{Knodell_2025}. In addition to the Greek Archaeological Service, universities, and the Archaeological Society at Athens, eighteen Foreign Archaeological Schools currently operate in Greece \citep{HellenicMinistry_Schools}. Alongside major systematic excavations, rescue excavations associated with infrastructure projects, such as Metro tunnelling and road construction, generate a continuously growing body of archaeological documentation.

The scale of this material makes systematic information retrieval difficult and resource-intensive. Existing search practices often require researchers to download large collections of documents and manually inspect individual PDF files \citep{Brandsen-2019}. The task is further complicated by terminological variation. Different expressions may refer to the same archaeological concept, while a single term may have multiple meanings. For example, the term Early Helladic (Πρωτοελλαδική) corresponds to the Early Bronze Age and may also be expressed as Πρώιμη Εποχή του Χαλκού or Πρώιμη Χαλκοκρατία. Conversely, the term Geometric (Γεωμετρικός) may refer not merely to shape but to a specific chronological and stylistic period in Greek archaeology.

These linguistic phenomena reduce the effectiveness of simple keyword-based search and create a need for methods capable of identifying and classifying archaeological concepts in context. Named Entity Recognition (NER) provides a suitable first step towards the automated structuring of information in large archaeological text collections. However, while domain-specific NER resources have been developed for other languages, such as Dutch and Italian (Section~\ref{sec:related_work}), to the best of our knowledge no dedicated NER dataset exists for Modern Greek archaeological texts.

This paper addresses this gap by introducing Archaeo-NER-Greek, a manually annotated named-entity dataset for Greek archaeological texts. The remainder of this paper is structured as follows. Section \ref{sec:related_work} reviews related work in domain-specific NER. In Section \ref{sec:methodology}, drawing on the work of \citet{BrandsenVerberneWansleebenLambers:2020}, we describe how the annotation schema was adapted to reflect the characteristics of Greek archaeological corpora and detail the dataset construction. Section~\ref{sec:evaluation} presents our experimental setup and results, comparing four supervised architectures (SpanMarker, GLiNER2, GreekBERT, and LoRA-adapted Qwen 3 8B) against eight open-weight large language models (LLMs) under zero- and few-shot prompting using offset-free evaluation. Section \ref{sec:resources} outlines the release of our resources for reproducibility, and Section \ref{sec:conclusion} concludes the paper.


\section{Related Work}
\label{sec:related_work}


The primary objective of NER is to convert unstructured text into structured data by detecting relevant words or phrases (spans) and assigning them to predefined categories known as entities. These entities traditionally include locations, organizations, and temporal expressions \citep{Jurafsky2025}. The term is in practice extended to include concepts that aren't entities per se. 

This has led to the development of domain-specific NER, where custom annotation schemes are designed to reflect the terminology and knowledge structures of a particular field \citep{Li2022NERsurvey}. In archaeology, this is especially important, as texts contain specialised references to artefacts, chronological periods, contexts, materials, and other domain-specific concepts that are not adequately captured by general-purpose schemas.

One of the most systematic efforts in this direction is presented by \citet{BrandsenVerberneWansleebenLambers:2020}, who developed a Dutch archaeological NER dataset comprising approximately 31,000 annotated spans. The annotation process involved human annotators, who manually identified six domain-specific entity types: \textsc{Artifact}, \textsc{time/period}, \textsc{location}, \textsc{context},
\textsc{material}, and \textsc{species}. The study drew on earlier work carried out in the context of ARIADNE \citep{ARIADNE}. The authors showed that their newly curated and more consistent dataset led to better results than the earlier ARIADNE corpus,  with the overall micro-$F_1$ score increasing from 0.51 to 0.70.

Building on the archaeological NER dataset introduced by \citet{BrandsenVerberneWansleebenLambers:2020}, \citet{BrandsenVerberneLambersWansleeben:2022} introduced ArcheoBERTje, a domain-specific BERT model further pre-trained on Dutch archaeological texts and fine-tuned for NER using six archaeological categories: \textsc{Artefact}, \textsc{Period}, \textsc{Location}, \textsc{Context}, \textsc{Material}, and \textsc{Species}. Their results showed that ArcheoBERTje outperformed both generic multilingual models and generic Dutch language models, such as BERTje, demonstrating the value of domain-specific pre-training for archaeological language processing. The authors also tested whether adding knowledge from an archaeological thesaurus improved performance. As no additional improvement was observed, they suggested that domain-specific pre-training may already capture much of the specialised terminology otherwise provided by external knowledge resources.

This work forms part of the broader AGNES project \citep{Brandsen-2019}, centred on the development of a specialised search system for Dutch archaeological grey literature. Within this context, archaeological entity recognition facilitates more precise retrieval and filtering by identifying domain-specific concepts and helping to address terminological variation and ambiguity arising from synonymy and polysemy.

Parallel work for the Italian language by \citet{diBuonoNolanoMonti:2023} proposed a semantically grounded NER methodology based on a subset of the CIDOC Conceptual Reference Model (CRM), an ontology widely used for cultural heritage information \citep{Doerr2003}. By integrating structured resources such as the ICCD Thesaurus and the Getty Art \& Architecture Thesaurus, their approach goes beyond general-domain entity types and aims to extract complex terminological compounds, such as \textit{marmo pario} (Parian marble), which are relevant to archaeological knowledge. Applied to item descriptions from Europeana's Archaeology Collection\footnote{\url{https://www.europeana.eu/en/collections/topic/80-archaeology}}, the resulting NEAT dataset contains 41,002 annotated spans classified according to CIDOC CRM classes, illustrating how ontology-driven annotation can support semantic interoperability within cultural heritage collections.

In the broader context of cultural heritage, \citet{Long2026} introduced ICHNER, a Chinese NER dataset for Intangible Cultural Heritage comprising 21,244 annotated entities across 7,779 samples and eight domain-specific categories. The authors also proposed a hybrid RoBERTa-KAN-MHA-CRF architecture, achieving an $F_1$ score of 87.81\% and outperforming baselines such as BERT-CRF and DiffusionNER. Although focusing on intangible heritage rather than archaeology, the study further demonstrates the value of domain-specific resources and tailored modeling for complex cultural texts.

\paragraph{Other NLP Approaches in Archaeology} Beyond NER, archaeological NLP has also been applied to metadata classification, semantic similarity, and information retrieval. \citet{BrandsenKoole:2021} examined the automatic assignment of time-period and site-type metadata to Dutch excavation reports, while \citet{SakahiraYamaguchiTerano:2023} explored semantic similarity between archaeological sites using document embeddings. At an institutional level, \citet{WrightEvansGreen:2023} showed how NLP can support metadata enrichment and improve access to archaeological collections within digital repositories. Together, these studies illustrate the wider potential of NLP for classifying, connecting, and improving access to archaeological information.

\paragraph{Extending NER for Greek Archaeological Texts} 
Although Greek NLP has developed across several tasks, it remains less resourced compared to English \citep{PapantoniouTzitzikas2024}. Existing resources include the CLARIN:EL national infrastructure for language resources and technologies\footnote{\url{https://www.clarin.gr/}}, the monolingual pretrained model GreekBERT \citep{greek-bert}, and several NER-related datasets. These include elNER \citep{Bartziokas2020elNER}, a manually annotated corpus of Greek newswire articles; the Wikipedia Events dataset \citep{Papantoniou2022WikipediaEvents}, an automatically constructed benchmark for Greek NER and entity linking containing 18,617 documents and 40,798 entity mentions across eight general-purpose entity types; and the datasets introduced by \citet{Angelidis2018NamedER}, comprising 254 annotated Greek legal documents.

While valuable, these resources were developed for general-domain, news, Wikipedia, or legal texts. Dedicated NER resources for Greek archaeological texts therefore remain limited. This gap motivates the development of a domain-specific annotation schema and an annotated corpus tailored to Greek archaeological discourse.



\section{Dataset and Annotation Methodology}
\label{sec:methodology}

In this section, we present the compilation, annotation schema, and quality validation of the domain-specific corpus.

\subsection{Corpus Creation}
\label{subsec:corpus_creation}

The corpus consists of 1,464 sentence-level textual units extracted from 99 distinct archaeological reports and publications, comprising 32,565 word tokens (7,806 word types) from official and scholarly Greek archaeological sources. Raw texts were automatically segmented into sentence-level units using \texttt{wtpsplit} \citep{frohmann-etal-2024-segment}, followed by manual verification of segment boundaries. We refer to these units as sentences, though some are titles or captions.

These publications span three decades, from 1996 to 2025, and represent different types of archaeological writing, ranging from short museum object descriptions to longer excavation reports and descriptions of archaeological sites and monuments. All texts are written in Modern Greek. The corpus includes both monotonic (93.58\%, or 1,370 sentences) and polytonic Greek (6.42\%, or 94 sentences), the latter occurring in publications of the Archaeological Society at Athens and kept in its original form. The texts range from Prehistory to the Byzantine period and cover different geographical regions of Greece. Differences in text length were taken into account. Of the 99 documents, 55 were included in full and 44 were represented by contiguous excerpts (typically opening or main descriptive sections), preventing lengthy publications from dominating the dataset. The original sequence of sentences within each passage was preserved, including sentences with no entity annotations (86 out of 1,464; 5.87\% of the corpus), distributed across the training, validation, and test splits (as 73, 7, and 6 sentences, respectively).

The selection criteria focused on diversity across geographical regions, archaeological periods, and textual genres, rather than statistical representativeness of Greek archaeological publications as a whole. Documents were selected from openly accessible sources across these dimensions, drawn from excavation reports published through the Hellenic Ministry of Culture, descriptions from the Online Collections of Movable Monuments, records from the Archaeological Cadastre, publications of the Archaeological Society at Athens, and selected texts from the CLARIN:EL corpus \textit{Archaeological Sites of Kos, Kalymnos, Nisyros}. Table~\ref{tab:corpus-composition} summarizes the corpus composition by textual genre and source, including the numbers of full texts and excerpts and their median lengths and ranges. Bibliographic references and source URLs for all 99 texts accompany the dataset release (Section~\ref{sec:resources}).


\begin{table*}[t]
\centering
\small
\begin{tabularx}{\textwidth}{@{}>{\raggedright\arraybackslash}X r r r r@{}}
\toprule
\textbf{Textual Genre / Source} &
\textbf{Docs (\%)} &
\textbf{Full} &
\textbf{Excerpts} &
\textbf{Median Sentences (Range)} \\
\midrule

Monument \& Site Descriptions (CLARIN:EL)
& 30 (30.3\%) & 30 & 0 & 18.0 (6--145) \\

Exhibit Descriptions (Online Collections of Movable Monuments)
& 23 (23.2\%) & 19 & 4 & 5.0 (2--10) \\

Archaeological Records (Archaeological Cadastre)
& 13 (13.1\%) & 3 & 10 & 6.0 (4--10) \\

Archaeological Society Publications (\emph{Archaiologike Ephemeris}, \emph{Praktika}, \emph{Ergon})
& 23 (23.2\%) & 3 & 20 & 5.0 (2--8) \\

Excavation Reports (Hellenic Ministry of Culture)
& 10 (10.1\%) & 0 & 10 & 10.5 (5--15) \\

\midrule
\textbf{Total}
& \textbf{99 (100\%)}
& \textbf{55}
& \textbf{44}
& \textbf{7.0 (2--145)} \\

\bottomrule
\end{tabularx}
\caption{Corpus composition by textual genre, source, and text length.}
\label{tab:corpus-composition}
\end{table*}

\subsection{Annotation Process}
\label{subsec:annotation_process}

The corpus was segmented into sentence-level units and imported into the Argilla\footnote{\url{https://www.argilla.io/}} annotation platform (Figure~\ref{fig:argilla_interface}) where annotations were performed manually.
To assess the clarity and reliability of the annotation guidelines and schema, a representative subset of 195 out of the 1,464 sentences (13.3\%) was independently annotated by two domain experts: one of the authors, a historian; and a second annotator, an archaeologist with extensive experience in excavation fieldwork and archaeological research. Before the main annotation phase, a pilot round of 20 sentences was conducted to identify ambiguities and refine entity definitions and span-boundary rules.

\begin{table*}[t]
\centering
\footnotesize
\renewcommand{\arraystretch}{1.25}

\begin{tabularx}{\textwidth}{
    >{\raggedright\arraybackslash}p{1.8cm}
    >{\raggedright\arraybackslash}X
    >{\raggedright\arraybackslash}X
}
\toprule
\textbf{Category} & \textbf{Description} & \textbf{Examples} \\
\midrule

\textsc{Artefact}
&
Any type of archaeological find.
&
\foreignlanguage{greek}{αμφορέας} (amphora),
\foreignlanguage{greek}{ενώτια} (earrings),
\foreignlanguage{greek}{σαρκοφάγος} (sarcophagus)
\\

\textsc{Context}
&
Stratigraphic units that contain finds; buildings and anthropogenic constructions \textit{in situ}.
&
\foreignlanguage{greek}{τοίχος} (wall),
\foreignlanguage{greek}{τάφος} (grave),
\foreignlanguage{greek}{Ιερό Απόλλωνος Αμυκλαίου}
(Sanctuary of Apollo Amyklaios)
\\

\textsc{Feature}
&
Stylistic, typological, and iconographic characteristics.
&
\foreignlanguage{greek}{δωρικός κίονας} (Doric column),
\foreignlanguage{greek}{ερυθρό\-μορφο αγγείο}
(red-figure vessel)
\\

\textsc{Location}
&
Cities, villages, locations, countries, rivers, and other geographical entities.
&
\foreignlanguage{greek}{Ακρωτήρι Θήρας}
(Akrotiri of Thera),
\foreignlanguage{greek}{οικισμός Θορικού}
(settlement of Thorikos)
\\

\textsc{Material}
&
The material from which an artefact or construction is made.
&
\foreignlanguage{greek}{χάλκινος} (bronze),
\foreignlanguage{greek}{μάρμαρο} (marble),
\foreignlanguage{greek}{χρυσός} (gold)
\\

\textsc{Period}
&
Archaeological periods and dates.
&
\foreignlanguage{greek}{Ύστερη Νεολιθική Περίοδος}
(Late Neolithic Period),
\foreignlanguage{greek}{2ος αι. μ.Χ.}
(2nd c. AD),
\foreignlanguage{greek}{1600 π.Χ.}
(1600 BC)
\\

\textsc{Person}
&
Historical or mythological figures.
&
\foreignlanguage{greek}{Αλέξανδρος} (Alexander),
\foreignlanguage{greek}{Κυβέλη} (Cybele)
\\

\textsc{Species}
&
Animal and plant species.
&
\foreignlanguage{greek}{αγελάδα} (cow),
\foreignlanguage{greek}{άκανθος} (acanthus)
\\

\bottomrule
\end{tabularx}

\caption{Definitions and representative examples of the eight entity categories included in the annotation schema.}
\label{tab:entity_guidelines}
\end{table*}

The annotation schema comprises eight entity categories: \textsc{Artefact}, \textsc{Context}, \textsc{Feature}, \textsc{Location}, \textsc{Material}, \textsc{Period}, \textsc{Person}, and \textsc{Species}. This schema was adapted from the archaeological NER schema of \citet{BrandsenVerberneWansleebenLambers:2020}. 
 To tailor the schema to Greek archaeological literature, two additional categories were introduced: \textsc{Feature}, which includes established stylistic, typological and iconographic characteristics that define an entity’s identity. It is about \textit{how} it was constructed, decorated, or classified. For example, annotating \textit{Doric} alongside \textit{temple} provides crucial typological information. It also enables retrieval based on shared traits (e.g., ``red-figure'' amphora vs.\ ``red-figure'' kylix), while distinguishing unrelated uses (e.g., ``Doric'' temple vs.\ ``Doric'' dialect). \textsc{Person} captures historical, mythological, and divine figures  (e.g., Apollo, Holy Mary) whose identification is essential for interpreting artworks, inscriptions, and religious architecture. It supports archaeological analysis by linking objects and monuments to the figures they depict, commemorate, invoke, or venerate. Furthermore, it helps resolve polysemy (e.g., Alpheios as a river [\textsc{Location}] vs.\ a god [\textsc{Person}]). The annotation guidelines define each category, specify span-boundary rules, and provide instructions for ambiguous cases (Table~\ref{tab:entity_guidelines}), with detailed guidelines provided in Appendix~\ref{app:guidelines}.

To evaluate inter-annotator agreement for entity extraction, we report pairwise $F_1$-score for exact span matches \citep{HripcsakRothschild:2005}, as it evaluates exact boundary and category alignment without being inflated by non-entity tokens. Annotation was conducted iteratively in two rounds. An initial preliminary round yielded an overall micro-averaged F1-score of 0.74, with error analysis revealing that most disagreements pertained to span boundaries (notably for \textsc{Location} and \textsc{Period}). 

Following joint review and guideline refinement, the 195-sentence subset was re-annotated, resulting in an overall micro-F1 of 0.89 and 73.8\% exact sentence-level match (144 out of 195 sentences). Detailed second-round metrics per entity category are presented in Table~\ref{tab:iaa-breakdown}. Strong consensus was demonstrated across all categories, ranging from 0.95 for \textsc{Location} to 0.83 for \textsc{Period}. 

Analysis of the remaining disagreements revealed that category label mismatches were almost eliminated (only 4 instances across 650 agreed spans). Boundary disagreements accounted for the vast majority of discrepancies (67 instances, with an average boundary offset of 6.03 characters), alongside minor unilateral omissions (5 spans annotated exclusively by Annotator A, 13 by Annotator B). All discrepancies in this 195-sentence subset (distributed across the training, validation, and test splits as 137, 29, and 29 sentences, respectively, covering 21.8\% of the test set) were reviewed and resolved through joint adjudication by both annotators. Following this phase, the first author applied the finalised guidelines to manually annotate the remaining 1,269 sentences, producing the 1,464-sentence gold-standard dataset.

While expert annotator availability precluded a second held-out IAA subset, we assessed annotation consistency across the full 1,464-sentence corpus by calculating label consistency across all repeated entity mentions. Of the 2,901 distinct mentions across the corpus, 723 appear across multiple sentences. Label consistency was high, with 97.10\% of repeated mention strings (702 out of 723) receiving identical labels across all occurrences. The remaining 21 conflicting surface forms (2.9\%) reflect genuine domain polysemy, in which the same term refers to different concepts. For example, \textit{drum} may denote a musical instrument and therefore be annotated as \textsc{Artefact}, whereas in the phrase \textit{dome drum} it refers to an architectural element and is annotated as \textsc{Context}.

\begin{table}[t]
\centering
\small
\begin{tabular}{lrrrr}
\toprule
\textbf{Category} & \textbf{Both} & \textbf{Only A} & \textbf{Only B} & \textbf{F1-Score} \\
\midrule
\textsc{Location} & 41 & 2 & 2 & 0.95 \\
\textsc{Material} & 74 & 4 & 5 & 0.94 \\
\textsc{Context}  & 206 & 21 & 18 & 0.91 \\
\textsc{Person}   & 24 & 4 & 1 & 0.91 \\
\textsc{Artefact} & 153 & 20 & 24 & 0.87 \\
\textsc{Feature}  & 69 & 10 & 10 & 0.87 \\
\textsc{Species}  & 17 & 2 & 4 & 0.85 \\
\textsc{Period}   & 66 & 13 & 14 & 0.83 \\
\midrule
\textbf{Micro F1} & \textbf{650} & \textbf{76} & \textbf{78} & \textbf{0.89} \\
\bottomrule
\end{tabular}
\caption{Inter-annotator agreement metrics and span counts per entity category for the 195-sentence subset, prior to final adjudication.}
\label{tab:iaa-breakdown}
\end{table}


\section{Evaluation and Experiments}
\label{sec:evaluation}

\subsection{Dataset Partitioning}
\label{subsec:partitioning}

The resulting annotated dataset, which we name Archaeo-NER-Greek, is partitioned document-wise into 79 training documents, 10 validation documents, and 10 test documents. This document-level split yields 1,180 sentence-level training instances, 151 validation instances, and 133 test instances. The sentence-level instances are the units used for model training and evaluation, while document-level grouping ensures that all units originating from the same report remain in the same partition, preventing data leakage and cross-document memorisation across splits. As detailed in Table~\ref{tab:eda-corpus-metrics}, entity density remains uniform across splits at an average of 15.75 entities per 100 tokens (3.50 entities per sentence), confirming consistent density across held-out sets.

The dataset exhibits a domain-typical class distribution dominated by \textsc{Context}, as archaeological texts often organise the discussion around contexts or layers, followed by the associated finds (\textsc{Artefact}) and chronological evidence (\textsc{Period}). To handle class imbalance under document-level constraints, random document-grouped split seeds were filtered to ensure non-zero class support across all partitions, guaranteeing that minority categories --such as \textsc{Person} and \textsc{Species}-- remain represented in both validation and test sets (Table~\ref{tab:eda-entity-distribution}).

\begin{table*}[t]
\centering
\small
\begin{tabular}{lrrrrrrr}
\toprule
\textbf{Split} & \textbf{Documents} & \textbf{Sentences} & \textbf{Tokens} & \textbf{Toks/Sent} & \textbf{Entities} & \textbf{Ents/Sent} & \textbf{Density} \\
\midrule
Train      & 79 & 1180 & 26028 & 22.06 & 4100 & 3.47 & 15.75 \\
Validation & 10 &  151 &  3849 & 25.49 &  567 & 3.75 & 14.73 \\
Test       & 10 &  133 &  2688 & 20.21 &  459 & 3.45 & 17.08 \\
\midrule
\textbf{Total} & \textbf{99} & \textbf{1464} & \textbf{32565} & \textbf{22.24} & \textbf{5126} & \textbf{3.50} & \textbf{15.74} \\
\bottomrule
\end{tabular}
\caption{Corpus statistics by document split and sentence-level split. 
Density is measured in entities per 100 tokens.}
\label{tab:eda-corpus-metrics}
\end{table*}

\begin{table}[t]
\centering
\small
\begin{tabular}{lrrrrr}
\toprule
\textbf{Category} & \textbf{Train} & \textbf{Val.} & \textbf{Test} & \textbf{Total} & \textbf{\%} \\
\midrule
\textsc{Context}  & 2090 & 268 & 251 & \textbf{2609} & 50.90\% \\
\textsc{Artefact} &  453 & 102 &  55 &  \textbf{610} & 11.90\% \\
\textsc{Period}   &  441 &  68 &  55 &  \textbf{564} & 11.00\% \\
\textsc{Location} &  307 &  44 &  27 &  \textbf{378} &  7.37\% \\
\textsc{Material} &  278 &  39 &  24 &  \textbf{341} &  6.65\% \\
\textsc{Feature}  &  256 &  36 &  32 &  \textbf{324} &  6.32\% \\
\textsc{Person}   &  192 &   4 &   9 &  \textbf{205} &  4.00\% \\
\textsc{Species}  &  83 &   6 &   6 &   \textbf{95} &  1.85\% \\
\midrule
\textbf{Total}    & \textbf{4100} & \textbf{567} & \textbf{459} & \textbf{5126} & \textbf{100.0\%} \\
\bottomrule
\end{tabular}
\caption{Entity category distribution across Train, Validation, and Test splits.}
\label{tab:eda-entity-distribution}
\end{table}

\subsection{Experimental Setup}
\label{subsec:experimental_setup}

\paragraph{Supervised Fine-Tuned Models}
We evaluate four models fine-tuned across five random seeds:
\begin{itemize}
    \item \textbf{GreekBERT} \citep{greek-bert}: A 110M-parameter monolingual Greek encoder fine-tuned as a 17-class IOB2 token classifier (15 epochs, batch size 16, learning rate $3 \times 10^{-5}$).
    \item \textbf{SpanMarker} \citep{aarsen_spanmarker}: An NER architecture that represents spans using start/end markers aligned to each candidate's boundary positions \citep{ye-etal-2022-packed} (GreekBERT backbone, \texttt{model\_max\_length}=256, \texttt{marker\_max\_length}=128, 15 epochs, batch size 8, learning rate $3 \times 10^{-5}$).
    \item \textbf{GLiNER2} \citep{Zaratiana2025GLiNER2}: A 308M-parameter bidirectional transformer span extractor that encodes natural-language task descriptions and entity definitions alongside the input text. We evaluate GLiNER2 under both zero-shot (confidence threshold $\tau = 0.5$) and LoRA fine-tuned settings ($r=4$, 20 epochs, effective batch size 4, learning rate $1 \times 10^{-4}$, cosine scheduler, validation-calibrated threshold $\tau \in [0.4, 0.8]$) using condensed label definitions (Appendix~\ref{app:gliner2_label_descriptions}) adapted from the annotation guidelines (Appendix~\ref{app:guidelines}) by one of the authors.
    \item \textbf{Qwen 3 8B} \citep{qwen3technicalreport}: A decoder-only LLM fine-tuned with rank-16 LoRA ($\alpha = 32$, \texttt{bf16}, 5 epochs, effective batch size 16, learning rate $2 \times 10^{-4}$, completion-only loss on JSON targets).
\end{itemize}

\paragraph{LLMs Evaluated via Zero- and Few-Shot Prompting}
We also evaluate open-weight LLMs spanning different parameter scales, architectures (dense vs.\ sparse Mixture-of-Experts), and Greek language adaptation:
\begin{itemize}
    \item \textbf{Llama 3.1 8B} \citep{grattafiori2024llama3herdmodels}
    \item \textbf{Krikri 8B} \citep{roussis-etal-2025-krikri}: Continually pre-trained and instruction-tuned from Llama 3.1 for Greek.
    \item \textbf{Phos-M3-14B} \citep{voukoutis2026phos}: Continually pre-trained from Ministral-3-14B for Greek and European languages, evaluated at its SFT preview stage (\texttt{sft-preview})\footnote{\url{https://huggingface.co/PharosAIFactory/Phos-M3-14B-sft-preview}}.
    \item \textbf{Gemma 4} \citep{gemmateam2026gemma4technicalreport}: \textbf{Gemma 4 26B} (MoE, 3.8B active) and \textbf{Gemma 4 31B} (dense).
    \item \textbf{Qwen}: \textbf{Qwen 3 32B} \citep{qwen3technicalreport} and \textbf{Qwen 3.8 27B} \citep{qwen38}.
    \item \textbf{DeepSeek V4.1 Flash} (552B MoE, 8B/16B active) \citep{deepseekai2026deepseekv41flashpushinglimitskv}
\end{itemize}

\paragraph{LLM Prompting and Generation Configuration}
\label{subsec:llm_prompting_config}

A structured system prompt instructs each model on the extraction task, provides the eight entity categories and their definitions, and specifies JSON output constraints (Appendix~\ref{app:llm_system_prompt}). It uses the same condensed label definitions as GLiNER2 (Appendix~\ref{app:gliner2_label_descriptions}) rather than the full annotation guidelines (Appendix~\ref{app:guidelines}), which degraded instruction following. For few-shot prompting ($k \in \{0, 1, 3, 5, 10\}$), we prepend $k$ annotated training sentences selected so that each added example covers as many previously unseen entity categories as possible.

We use a temperature of $0.0$ ($0.4$ with top-$p = 0.95$ for Phos-M3-14B, per its staging endpoint configuration) and a maximum of $2048$ generated tokens. For models supporting configurable reasoning (Qwen 3 32B, Qwen 3.8 27B, Gemma 4 31B, DeepSeek V4.1 Flash), reasoning tokens are disabled (\texttt{effort = none}) to avoid truncating the JSON output within the token limit.


\paragraph{Evaluation Metrics}
We report micro-averaged Precision (P), Recall (R), and F1-score ($F_1$), macro-averaged $F_1$ (the unweighted mean across all eight categories, each having non-zero support on the fixed test set), and per-category scores. For supervised models, metrics are computed per seed and reported as mean and standard deviation across the five random seeds. Because our LLM prompts request JSON mention strings rather than character offsets (which subword-tokenized LLMs cannot reliably count), we discard offsets for extractive models as well so all systems are scored identically. We use two custom offset-free, within-category multiset protocols.

\textbf{Mention-Level Exact Match (Primary).} For each sentence and category, predicted and gold mention strings are matched one-to-one as multisets by exact unnormalized surface string (preserving case and diacritics to keep the primary metric strict; only $5$ of $459$ gold test mentions repeat within a sentence and category). Unmatched predictions count as false positives and unmatched gold mentions as false negatives, so category errors are penalized in both the predicted and gold categories.

\textbf{Token-Level Partial Match (Complementary).} For each sentence and category, all predicted and all gold mention strings are pooled into word-token multisets (lowercased, diacritic-stripped, and punctuation-free for robustness to surface variation) and compared via multiset intersection. Overlapping tokens count as true positives, unmatched predicted tokens as false positives, and unmatched gold tokens as false negatives. Precision, recall, and $F_1$ are computed over token counts rather than mention counts, weighting longer entities proportionally more. Because tokens from all mentions in a sentence and category are combined rather than scored mention by mention, this is a lenient overlap measure that credits partial boundaries.

\subsection{Results and Discussion}
\label{subsec:results}

Tables~\ref{tab:overall-comparison} and~\ref{tab:per-category} summarize test-set performance ($N=133$) for all models, with full results in Appendix~\ref{app:kshot_results}. We discuss results below, where, unless stated otherwise, $F_1$ scores denote Mention-Level Exact Match Micro-$F_1$.

\subsubsection{Supervised Fine-Tuned Models}
\label{subsubsec:supervised}

To establish a baseline before fine-tuning, we evaluate zero-shot GLiNER2 (provided only with the condensed label definitions; $\tau=0.5$), which achieves an $F_1$ of $0.30$ (P: $0.39$, R: $0.24$). 

Fine-tuning on the training split ($N=1,180$) raises $F_1$ to $0.75$--$0.78$ across all four supervised models (Table~\ref{tab:overall-comparison}). Span-based encoders obtain the highest $F_1$, with SpanMarker ($0.78$) and GLiNER2 LoRA ($0.77$) performing within one standard deviation of each other, even though SpanMarker uses roughly a third of the parameters (110M vs.\ 308M) and no label definitions. Between the two 110M models sharing the GreekBERT backbone, SpanMarker outperforms IOB2 GreekBERT ($0.78$ vs.\ $0.75$), driven by higher precision ($0.78$ vs.\ $0.72$; recall: $0.77$ vs.\ $0.79$). Fine-tuning Qwen 3 8B with LoRA reaches $0.75$, matching GreekBERT. Under Token-Level Partial Match, however, GreekBERT achieves the highest score ($0.85$, Recall: $0.87$, vs.\ $0.80$--$0.82$ for the other supervised models), indicating that its lower $F_1$ reflects boundary mismatches rather than missed entity tokens.

Across categories (Table~\ref{tab:per-category}), supervised models score between $0.78$ and $0.84$ $F_1$ on \textsc{Context} and \textsc{Period}, while performance drops or varies more on lower-support categories such as \textsc{Person} ($N=9$; $0.60$--$0.74$) and \textsc{Species} ($N=6$; $0.45$--$0.59$).


\begin{table*}[t]
\centering
\resizebox{\textwidth}{!}{%
\small
\begin{tabular}{llcccccccc}
\toprule
 & & \multicolumn{4}{c}{\textbf{Mention-Level Exact Match}} & \multicolumn{4}{c}{\textbf{Token-Level Partial Match}} \\
\cmidrule(lr){3-6} \cmidrule(lr){7-10}
\textbf{Model} & \textbf{Setup} & \textbf{P} & \textbf{R} & \textbf{Micro-$F_1$} & \textbf{Macro-$F_1$} & \textbf{P} & \textbf{R} & \textbf{Micro-$F_1$} & \textbf{Macro-$F_1$} \\
\midrule
\multicolumn{10}{l}{\textit{Open-Weight LLMs (Zero- and Few-Shot)}} \\
\midrule
Gemma 4 31B & 0-shot & 0.62 & 0.63 & 0.63 & 0.60 & 0.72 & 0.84 & 0.77 & 0.68 \\
 & 5-shot & 0.63 & 0.69 & 0.66 & 0.63 & 0.72 & 0.86 & 0.78 & 0.69 \\
Qwen 3.8 27B & 0-shot & 0.58 & 0.55 & 0.56 & 0.55 & 0.69 & 0.75 & 0.72 & 0.65 \\
 & 5-shot & 0.61 & 0.67 & 0.64 & 0.56 & 0.67 & 0.83 & 0.74 & 0.64 \\
DeepSeek V4.1 Flash & 0-shot & 0.53 & 0.60 & 0.56 & 0.52 & 0.62 & 0.81 & 0.70 & 0.60 \\
 & 5-shot & 0.60 & 0.64 & 0.62 & 0.58 & 0.69 & 0.83 & 0.75 & 0.66 \\
Gemma 4 26B (MoE) & 0-shot & 0.58 & 0.53 & 0.55 & 0.53 & 0.69 & 0.75 & 0.72 & 0.63 \\
 & 5-shot & 0.57 & 0.59 & 0.58 & 0.55 & 0.68 & 0.77 & 0.72 & 0.63 \\
Phos-M3-14B & 0-shot & 0.48 & 0.47 & 0.48 & 0.42 & 0.58 & 0.64 & 0.61 & 0.54 \\
 & 5-shot & 0.49 & 0.56 & 0.52 & 0.50 & 0.58 & 0.67 & 0.62 & 0.56 \\
Qwen 3 32B & 0-shot & 0.42 & 0.54 & 0.47 & 0.42 & 0.48 & 0.71 & 0.57 & 0.48 \\
 & 5-shot & 0.48 & 0.55 & 0.51 & 0.45 & 0.53 & 0.71 & 0.60 & 0.50 \\
Llama 3.1 8B & 0-shot & 0.16 & 0.27 & 0.20 & 0.24 & 0.26 & 0.44 & 0.33 & 0.33 \\
 & 5-shot & 0.37 & 0.41 & 0.39 & 0.35 & 0.49 & 0.50 & 0.50 & 0.44 \\
Krikri 8B & 0-shot & 0.20 & 0.14 & 0.17 & 0.17 & 0.27 & 0.23 & 0.25 & 0.24 \\
 & 5-shot & 0.33 & 0.33 & 0.33 & 0.33 & 0.43 & 0.50 & 0.46 & 0.42 \\
\midrule
\multicolumn{10}{l}{\textit{Supervised Fine-Tuned Models (5 seeds, mean $\pm$ std)}} \\
\midrule
SpanMarker (110M) & Full FT & 0.78$\pm$0.02 & 0.77$\pm$0.03 & \textbf{0.78$\pm$0.02} & \textbf{0.74$\pm$0.01} & 0.84$\pm$0.01 & 0.79$\pm$0.04 & 0.81$\pm$0.02 & 0.74$\pm$0.01 \\
GLiNER2 (308M) & LoRA & 0.78$\pm$0.03 & 0.76$\pm$0.02 & 0.77$\pm$0.01 & 0.72$\pm$0.02 & 0.85$\pm$0.04 & 0.76$\pm$0.02 & 0.80$\pm$0.01 & 0.73$\pm$0.03 \\
GreekBERT (110M) & Full FT & 0.72$\pm$0.02 & 0.79$\pm$0.02 & 0.75$\pm$0.02 & 0.68$\pm$0.02 & 0.84$\pm$0.02 & 0.87$\pm$0.01 & \textbf{0.85$\pm$0.01} & \textbf{0.75$\pm$0.02} \\
Qwen 3 8B & LoRA & 0.76$\pm$0.02 & 0.74$\pm$0.01 & 0.75$\pm$0.02 & 0.68$\pm$0.02 & 0.83$\pm$0.03 & 0.80$\pm$0.01 & 0.82$\pm$0.02 & 0.70$\pm$0.03 \\
\bottomrule
\end{tabular}
}
\caption{Test-set performance ($N=133$) under Mention-Level Exact Match and Token-Level Partial Match (token-count multiset overlap; Section~\ref{subsec:experimental_setup}) across open-weight LLMs (zero- and 5-shot prompting) and supervised fine-tuned models (mean $\pm$ std over five random seeds). GLiNER2 zero-shot ($\tau=0.5$) achieves 0.30 Exact Micro-$F_1$ (0.39 Token Micro-$F_1$), reported in Section~\ref{subsubsec:supervised}. Full scores, including $k \in \{0,1,3,5,10\}$ LLM results, appear in Appendix~\ref{app:kshot_results}.}
\label{tab:overall-comparison}
\end{table*}

\begin{table*}[t]
\centering
\resizebox{\textwidth}{!}{%
\small
\begin{tabular}{lr ccc ccc ccc ccc ccc}
\toprule
 & & \multicolumn{3}{c}{\textbf{SpanMarker (110M)}} & \multicolumn{3}{c}{\textbf{GLiNER2 (308M)}} & \multicolumn{3}{c}{\textbf{GreekBERT (110M)}} & \multicolumn{3}{c}{\textbf{Qwen 3 8B}} & \multicolumn{3}{c}{\textbf{Gemma 4 31B (5-shot)}} \\
\cmidrule(lr){3-5} \cmidrule(lr){6-8} \cmidrule(lr){9-11} \cmidrule(lr){12-14} \cmidrule(lr){15-17}
\textbf{Category} & \textbf{$N$} & \textbf{P} & \textbf{R} & \textbf{$F_1$} & \textbf{P} & \textbf{R} & \textbf{$F_1$} & \textbf{P} & \textbf{R} & \textbf{$F_1$} & \textbf{P} & \textbf{R} & \textbf{$F_1$} & \textbf{P} & \textbf{R} & \textbf{$F_1$} \\
\midrule
\textsc{Context} & 251 & 0.81 & 0.79 & \textbf{0.80} & 0.80 & 0.76 & 0.78 & 0.77 & 0.80 & 0.79 & 0.79 & 0.78 & 0.79 & 0.67 & 0.69 & 0.68 \\
\textsc{Artefact} & 55 & 0.72 & 0.69 & 0.70 & 0.86 & 0.66 & \textbf{0.75} & 0.67 & 0.68 & 0.67 & 0.73 & 0.61 & 0.66 & 0.66 & 0.78 & 0.72 \\
\textsc{Period} & 55 & 0.87 & 0.81 & \textbf{0.84} & 0.84 & 0.84 & \textbf{0.84} & 0.76 & 0.85 & 0.80 & 0.83 & 0.82 & 0.83 & 0.78 & 0.64 & 0.70 \\
\textsc{Location} & 27 & 0.76 & 0.77 & \textbf{0.77} & 0.58 & 0.67 & 0.62 & 0.62 & 0.77 & 0.68 & 0.64 & 0.70 & 0.67 & 0.55 & 0.78 & 0.65 \\
\textsc{Material} & 24 & 0.75 & 0.79 & 0.77 & 0.85 & 0.89 & \textbf{0.87} & 0.58 & 0.81 & 0.67 & 0.81 & 0.75 & 0.78 & 0.71 & 0.83 & 0.77 \\
\textsc{Feature} & 32 & 0.74 & 0.68 & 0.71 & 0.79 & 0.76 & \textbf{0.77} & 0.64 & 0.73 & 0.68 & 0.69 & 0.51 & 0.58 & 0.43 & 0.41 & 0.42 \\
\textsc{Person} & 9 & 0.60 & 0.98 & \textbf{0.74} & 0.49 & 0.87 & 0.63 & 0.56 & 0.93 & 0.70 & 0.49 & 0.80 & 0.60 & 0.25 & 0.78 & 0.38 \\
\textsc{Species} & 6 & 0.62 & 0.57 & 0.59 & 0.57 & 0.50 & 0.52 & 0.49 & 0.43 & 0.45 & 0.66 & 0.43 & 0.52 & 0.60 & 1.00 & \textbf{0.75} \\
\bottomrule
\end{tabular}
}
\caption{Per-category Mention-Level Exact Match Precision, Recall, and $F_1$ on the test set ($N=459$ gold mentions) for the four supervised fine-tuned models (5-seed mean) and the highest-scoring 5-shot LLM (Gemma 4 31B). Bold indicates the highest $F_1$ per category. Full per-category scores for all open-weight LLMs appear in Appendix~\ref{app:kshot_results}.}
\label{tab:per-category}
\end{table*}

\subsubsection{LLM Performance}
\label{subsec:llm_insights}

Under zero- and few-shot prompting (Tables~\ref{tab:overall-comparison} and~\ref{tab:app-kshot}), evaluated LLMs score between $0.17$ and $0.66$, remaining below the supervised fine-tuned models ($0.75$--$0.78$). The comparison is restricted to the evaluated open-weight models and prompting setup; commercial frontier models were not tested.

Adding examples ($k \in \{0, 1, 3, 5, 10\}$; Appendix~\ref{app:kshot_results}) raises $F_1$ across every model, with the largest relative gains on the 8B models (Llama 3.1 8B: $0.20$ to $0.42$ at $k=10$; Krikri 8B: $0.17$ to $0.33$ at $k=5$). Mid-sized and larger models peak at $k=3$ (Gemma 4 26B, Phos-M3-14B) or $k=5$ (Gemma 4 31B, Qwen 3.8 27B, DeepSeek V4.1 Flash, Qwen 3 32B) and plateau or decline at $k=10$.

Parameter count alone does not determine extraction accuracy: dense Gemma 4 31B ($0.66$ at $k=5$) outperforms both Gemma 4 26B MoE ($0.58$) and Qwen 3 32B ($0.51$), while Greek-adapted Phos-M3-14B ($0.52$ at $k=5$) matches or slightly exceeds Qwen 3 32B. We observed that Krikri 8B frequently wrapped JSON objects in markdown formatting or explanatory text despite prompt prohibitions, causing parsing failures. Across the top three 5-shot LLMs (Gemma 4 31B, Qwen 3.8 27B, DeepSeek V4.1 Flash), Token-Level Partial Match Recall reaches $0.83$--$0.86$ (Token $F_1$: $0.74$--$0.78$), showing that these models frequently locate entity tokens while missing exact span boundaries.

\subsubsection{Error Analysis}
\label{subsubsec:error_analysis}

\begin{figure*}[t]
\begin{subfigure}{.5\textwidth}
    \centering
    \includegraphics[width=1\linewidth]{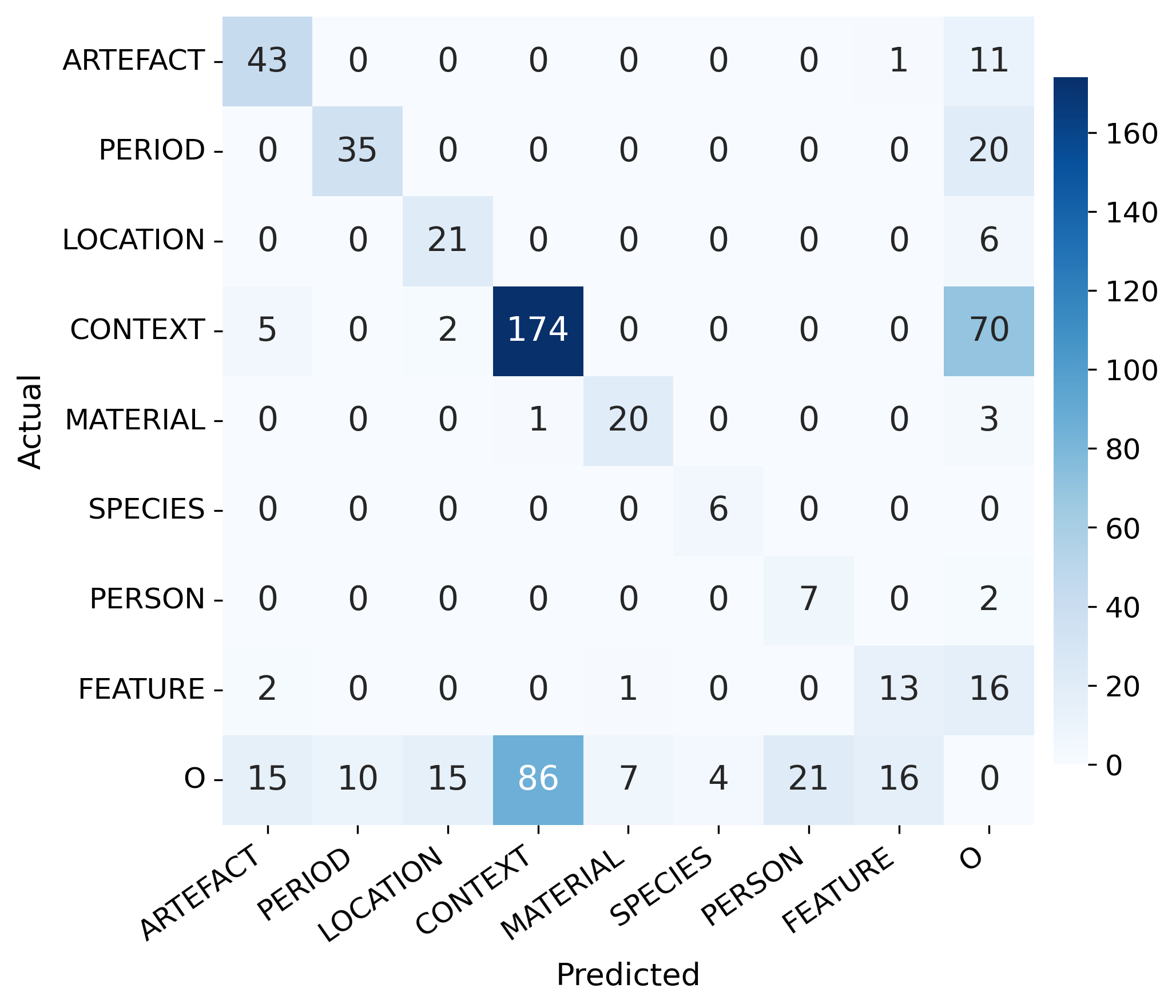}
    \caption{\label{fig:cm_gemma}Gemma 4 31B, 5-shot}
\end{subfigure}%
\begin{subfigure}{.5\textwidth}
    \centering
    \includegraphics[width=1\linewidth]{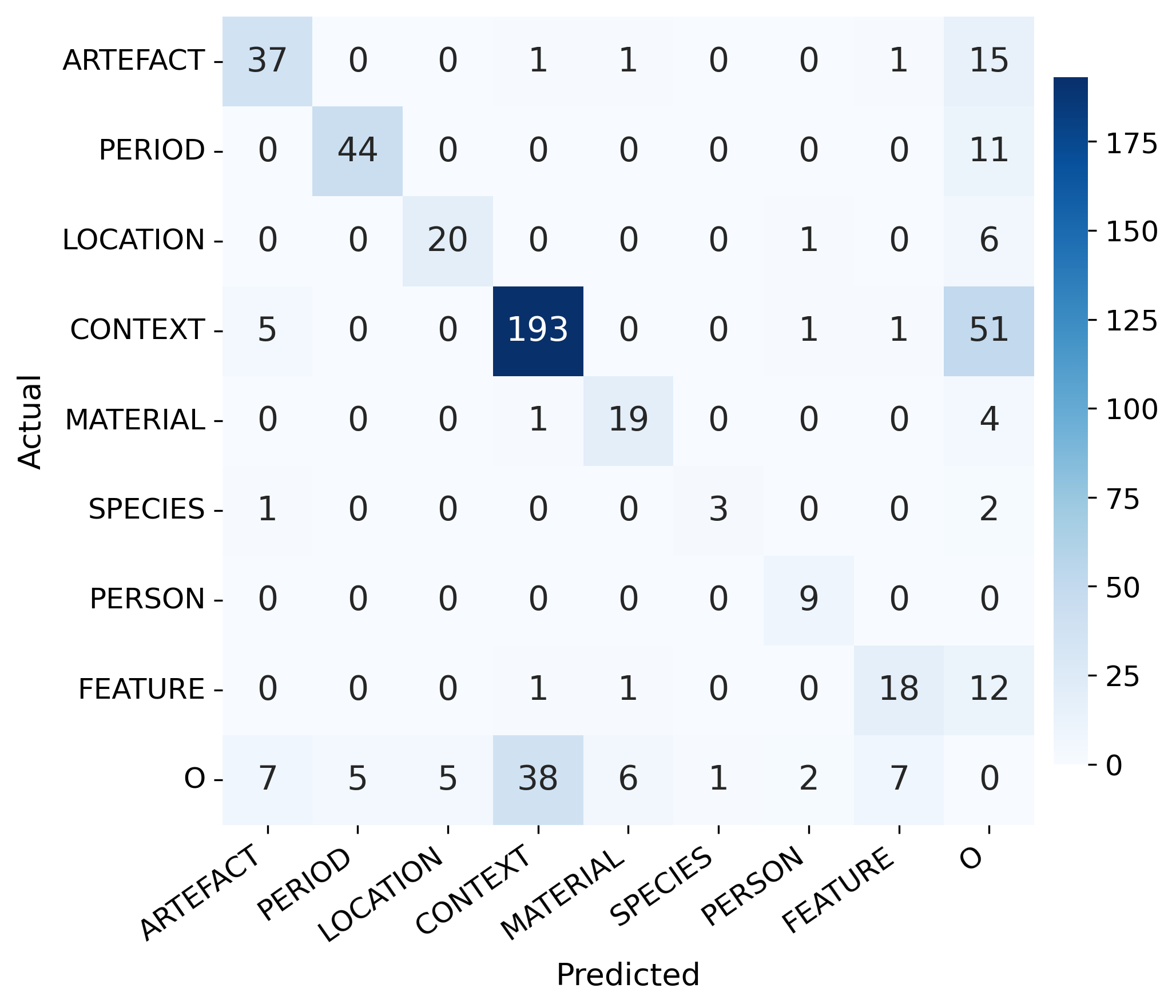}
    \caption{\label{fig:cm_spanmarker}SpanMarker, seed 42}
\end{subfigure}%
  \caption{\label{fig:cms} Confusion matrices for the highest-scoring 5-shot LLM (Gemma 4 31B) and supervised model (SpanMarker, seed~42) on the test set ($N=133$).}
\end{figure*}

Figure~\ref{fig:cms} compares the exact-match error distributions of the highest-scoring 5-shot LLM (Gemma 4 31B: 319 exact matches, 12 cross-category errors, 128 missed gold mentions, 174 false positives) and the highest-scoring supervised model (SpanMarker, seed~42: 343 exact matches, 15 cross-category errors, 101 missed mentions, 71 false positives). Across all five seeds, GLiNER2 records fewer cross-category errors on average ($6.8$) than SpanMarker ($16.4$), GreekBERT ($13.2$), or Qwen 3 8B ($15.0$), while producing more missed mentions on seed~42 (118 vs.\ 101 for SpanMarker).

The \textsc{Context} category ($251/459$ test mentions, $55\%$) accounts for the largest share of both false negatives and false positives in Gemma 4 31B (70 missed, 86 false positives) and SpanMarker (51 missed, 38 false positives). Qualitatively, Gemma 4 31B truncates \foreignlanguage{greek}{\textit{αδιατάρακτο στρώμα}} [undisturbed layer] to \foreignlanguage{greek}{\textit{στρώμα}} (missed entirely by SpanMarker and GLiNER2) and spuriously labels generic \foreignlanguage{greek}{\textit{κατασκευής}} [structure] as \textsc{Context}, while both SpanMarker and GLiNER2 spuriously extract non-stratigraphic \foreignlanguage{greek}{\textit{επιχώσεις}} [fills] as \textsc{Context}.

Across both models, boundary errors frequently involve multi-word phrases containing embedded modifiers or parenthetical dates. Gemma 4 31B merges separate \textsc{Period} annotations into a single span (\foreignlanguage{greek}{\textit{Πρωτοελλαδικής και Μεσοελλαδικής περιόδου (3200/3000 -- 1600 π.Χ.)}}) and combines \textsc{Feature} modifiers with \textsc{Context} heads (e.g., \foreignlanguage{greek}{\textit{Ιωνικό ημικυκλικό οικοδόμημα}}). Similarly, both SpanMarker and GLiNER2 merge \textsc{Context} and \textsc{Feature} into a single \textsc{Context} span (\foreignlanguage{greek}{\textit{ναό εν παραστάσι}}). Remaining cross-category errors include gold \textsc{Context} mentions predicted as \textsc{Artefact} (e.g., \foreignlanguage{greek}{\textit{περιρραντήριο}} and \foreignlanguage{greek}{\textit{αρχιτεκτονικά μέλη}} in Gemma 4 31B; \foreignlanguage{greek}{\textit{επιστύλιο}}, \foreignlanguage{greek}{\textit{γείσο}}, and \foreignlanguage{greek}{\textit{βάθρο αγάλματος}} in SpanMarker). Because flat non-overlapping annotation forces modifier--head expressions to be split into disjoint spans, future modeling on this corpus may benefit from nested NER schemes that represent overlapping entities directly.


\section{Resources and Reproducibility}
\label{sec:resources}

We release the source code, data-processing scripts, training and evaluation pipelines, and saved test-set predictions and metric summaries in a public repository\footnote{\url{https://github.com/Stav788/archaeo-ner-greek}}. The annotated dataset is released on Hugging Face\footnote{\url{https://huggingface.co/datasets/Stalexan/archaeo-ner-greek}} under CC BY-NC 4.0.

\paragraph{Computational Budget}
Local supervised training (five seeds each for GreekBERT, SpanMarker, GLiNER2 LoRA, and Qwen 3 8B LoRA) and Krikri 8B inference were executed on single NVIDIA GB10 128GB GPUs. Five-seed training consumed approximately 0.14 GPU hours for GreekBERT, 0.89 GPU hours for SpanMarker, 5.7 GPU hours for Qwen 3 8B LoRA, and 15 GPU hours for GLiNER2 LoRA ($\approx 22$ GPU hours total). Inference for Phos-M3-14B was executed on the Pharos AI Factory staging endpoint, and inference for Gemma 4 31B, Qwen 3.8 27B, DeepSeek V4.1 Flash, Gemma 4 26B, Qwen 3 32B, and Llama 3.1 8B was conducted via the OpenRouter API, incurring a total API cost under \$10 across all reported and preliminary runs.

\section{Conclusions}
\label{sec:conclusion}

This paper introduced Archaeo-NER-Greek, a manually annotated NER dataset 
comprising 1,464 sentences from 99  Modern Greek archaeological texts across site and exhibit descriptions, cadastre records, scholarly publications, and excavation reports. Across evaluated models on this first version of the dataset, supervised fine-tuning of compact encoders (SpanMarker: $0.78$, GLiNER2: $0.77$, GreekBERT: $0.75$) and LoRA adaptation of Qwen 3 8B ($0.75$) outperformed zero- and few-shot prompting of the eight evaluated open-weight LLMs ($\le 0.66$), while error analysis identified modifier--head boundary merges and \textsc{Context} vs.\ \textsc{Artefact} confusions as primary error sources. Future work will explore nested annotation schemes and semi-automated annotation pipelines to expand coverage for Greek cultural heritage information extraction.

\section*{Ethical Considerations}
The dataset is based on published archaeological texts and contains neither personally identifiable information nor offensive content. The second annotator who participated in the inter-annotator agreement (IAA) evaluation was a volunteer and provided consent for their annotations to be used in this research.

The intended beneficiaries are archaeologists, cultural heritage institutions, and digital humanities researchers building search, indexing, and knowledge-base tools over Modern Greek archaeological texts. However, uneven category coverage and extraction errors can distort retrieval. Automatically extracted spans should therefore assist human-in-the-loop curation rather than serve as authoritative heritage metadata.

AI assistants were used for language editing, paper formatting, and coding assistance.

\section*{Limitations}
\paragraph{Corpus Size and Category Sparsity.} Archaeo-NER-Greek comprises 1,464 Modern Greek sentences (133 in the test split), with small test support for rare categories (\textsc{Person}: 9; \textsc{Species}: 6), leading to higher cross-seed variance on those classes. The 99 source texts were selected for diversity across sources, periods, and regions rather than statistical representativeness of Greek archaeological literature.

\paragraph{Flat Annotation Schema.} The eight-category schema enforces non-overlapping flat spans, requiring nested expressions to be flattened (e.g., \textit{Ναός του Απόλλωνα} [Temple of Apollo] as \textsc{Context} rather than \textsc{Context} + \textsc{Person}).

\paragraph{Offset-Free Evaluation.} Evaluation omits character offsets so extractive and generative models can be scored identically, and Token-Level Partial Match pools tokens per sentence and category rather than pairing individual mentions.

\paragraph{Model Scope.} Our LLM evaluation covers eight open-weight models under zero- and few-shot prompting; commercial frontier models were not tested. 

\section*{Acknowledgements}
Part of this work was done in the context of the first author's thesis. This work was also partially funded by the Pharos AI Factory project (European High-Performance Computing Joint Undertaking (JU) grant agreement No 101234269 and the Greek Ministry of Digital Governance). We thank the volunteer archaeologist who co-annotated and adjudicated the 195-sentence inter-annotator agreement subset, as well as the anonymous EACL 2027 reviewers and Area Chair for valuable and constructive feedback. 

\bibliography{thesis_biblio}


\appendix

\twocolumn[{%
\section{Annotation Interface}
\label{app:argilla}
\begin{center}
    \includegraphics[width=\textwidth]{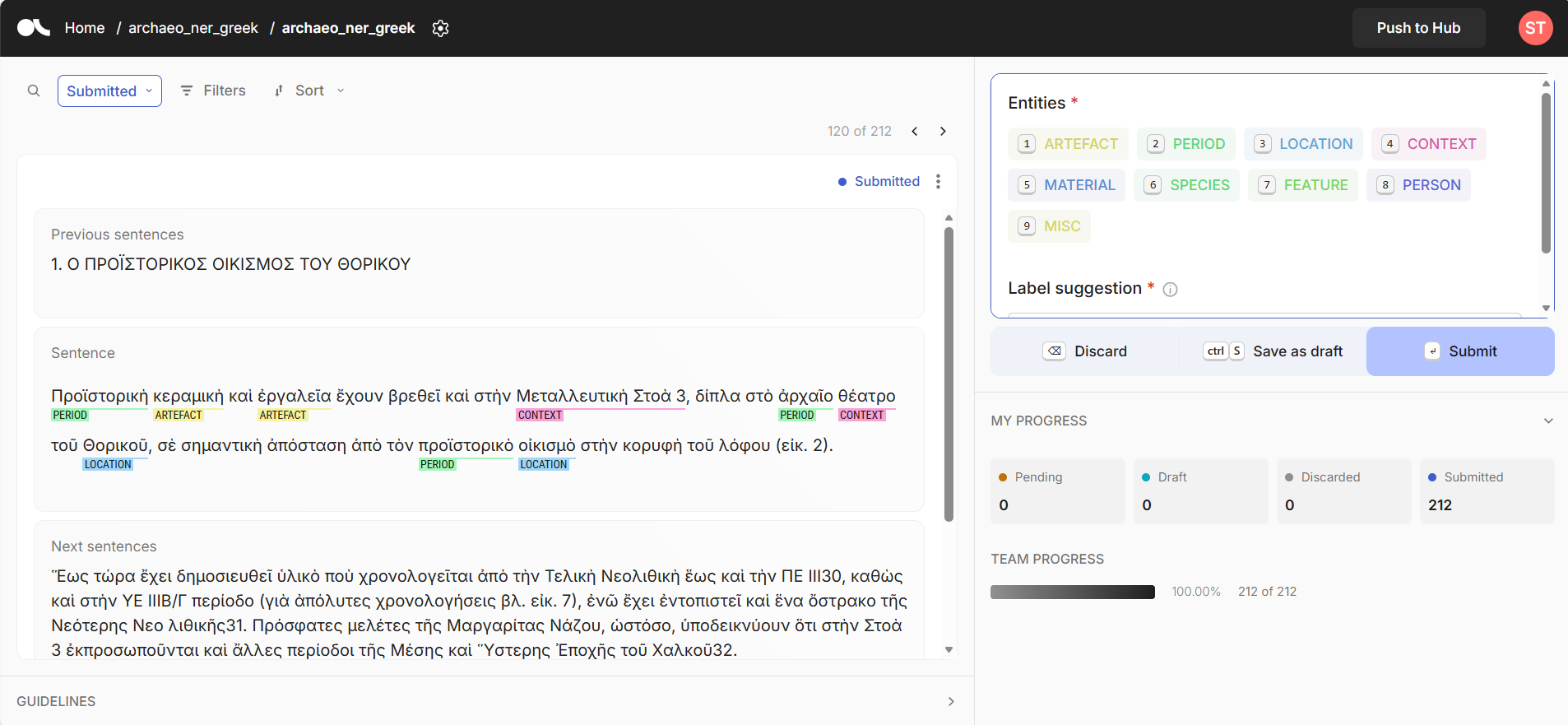}
    \captionof{figure}{Screenshot of the Argilla platform configured for the Archaeo-NER-Greek task.}
    \label{fig:argilla_interface}
\end{center}
\vspace{1.5em}
}]

\begingroup
\small                             
\linespread{1.2}\selectfont        
\setlength{\lineskip}{0pt}         
\setlength{\lineskiplimit}{-10pt}    

\section{Annotation Guidelines for Archaeo\-logical Entities}
\label{app:guidelines}
\selectlanguage{english}
\emergencystretch=3em
\sloppy

This document provides guidelines for labelling 8 different types of archaeological concepts —characterised as entities— within archaeological texts and excavation reports. These entities are: \textbf{ARTEFACT}, \textbf{PERIOD}, \textbf{LOCATION}, \textbf{CONTEXT}, \textbf{MATERIAL}, \textbf{SPECIES}, \textbf{PERSON}, and \textbf{FEATURE}.

\section*{General Guidelines}

\begin{itemize}
    \item \textbf{Annotate only the head term}; e.g., από τον χώρο του «ναυαγίου», στο σώμα των «αγγείων» (the ``shipwreck'' area; the body of the ``vessels'').
    
    \item \textbf{Articles, punctuation marks, and whitespaces} are not included in the annotation, e.g., προς τα «τέλη 12ου/αρχές 13ου αι.» (of the ``late 12th/early 13th c.'').
    
    \item \textbf{Do not annotate general terms} without any further specification. E.g., «οικισμός» (``settlement''), «εύρημα» (``find''), «αρχιτεκτονική κατασκευή» (``architectural construction''), «οικοδόμημα» (``building'').
    
    \item \textbf{If the same term is repeated}, annotate it every time it appears.
    
    \item \textbf{Only when a descriptive adjective combined with a noun forms a single concept}, annotate them as one span. E.g., «διπλός πέλεκυς» (``double axe''), «Ναυάγιο Αντικυθήρων» (``Antikythera Shipwreck''), «αναθηματική στήλη» (``votive stele''), «βάση του άμβωνα» (``ambon base'').
    
    \item \textbf{Do not annotate words indicating quantity, size, or orientation} (e.g., πολλά «εργαλεία» – many ``tools''; μικρά «ναΰδρια» – small ``shrines''; νότιος «τοίχος» – south ``wall'').
    \begin{itemize}
        \item \textit{However:} If such words are part of a conventional name, they are annotated as one span. E.g., «νότια βασιλική» (``South Basilica'').
        
    \end{itemize}

    \item \textbf{When a term is explained in parentheses}, annotate the original term and the explanation separately. E.g., «μαλαχίτη» («οξείδιο του χαλκού») – ``malachite'' (``copper oxide'').
    
    \item \textbf{Hyphens (-) and slashes (/)} mark boundaries between different entities, unless they form a single concept or are part of an established unified name or period, in which case they are retained within the same span. E.g., «πρόσταση-εξώστης» (``porch-balcony''); «ΥΕ ΙΙΙΒ/Γ» (``LH IIIB/C'').
\end{itemize}

\section*{Entity Definitions}

\subsection*{ARTEFACT}
Any type of archaeological find, regardless of size.
\begin{itemize}
    \item Annotate adjectives together with the ARTEFACT only when they form a single unified concept (e.g., «οικιακό σκεύος» – ``domestic vessel''; «αναθηματική στήλη» – ``votive stele''). However, adjectives indicating material (e.g., «μεταλλικό» εργαλείο – ``metal'' tool) or a chronological period (e.g., «γεωμετρικός» αμφορέας – ``geometric'' amphora) must be annotated separately as MATERIAL and PERIOD entities respectively.
    \item This entity includes architectural or structural members when they occur as detached, movable individual elements, rather than as in-situ parts of a monument or building. (e.g., τμήμα «επιτύμβιας στήλης» – a fragment of a ``funerary stele'').

    \item Distinguish when a material constitutes an ARTEFACT and when it is the material of an ARTEFACT. For example, bones as finds in a grave belong to ARTEFACT, whereas bones as the material of another object (e.g., «οστέινο» εργαλείο – ``bone'' tool) are annotated as MATERIAL.
    \item Objects represented in iconographic scenes and reliefs (e.g., jewelry, weapons, furniture) are annotated as ARTEFACT.
    \item Literary works, inscriptions, and every type of alphabet are annotated as
\textsc{ARTEFACT}, e.g.,
\foreignlanguage{greek}{Ἡ «ἐπιγραφή», ἀποτελούμενη ἀπὸ «συλλαβογράμματα» τῆς
«Γραμμικῆς Α γραφῆς» καὶ ἕνα «ἰδεόγραμμα»}
(The ``inscription'', consisting of ``syllabograms'' of the
``Linear A script'' and an ``ideogram'').
\item Objects depicted on artefacts or works of art are annotated as ARTEFACT (e.g., holding a «τύμπανο» – ``drum'' with the left hand and a «φιάλη» – ``phiale'' with the right).

\end{itemize}

\subsection*{PERIOD}
Archaeological periods and dates. E.g., «βυζαντινός» ναός, «προϊστορικός» οικισμός του Θορικού (``Byzantine'' church; ``prehistoric'' settlement of Thorikos).
\begin{itemize}
    \item Do not annotate modern-era periods and dates.
    \item Exclude prefixes like ``until'' (μέχρι), ``about/approximately'' (περίπου); annotate only the period.
    \item Annotate surrounding words for multi-year spans. E.g., «από τον 2ο μέχρι το τέλος του 6ου αι. μ.Χ.» (``from the 2nd until the end of the 6th c. AD'').
    \item Annotate entire period names. E.g., «ύστερη νεολιθική περίοδος» (``Late Neolithic period'').
    \item Period abbreviations are annotated as a single span (e.g., «ΥΕ ΙΙΙΒ/Γ» – ``LH IIIB/C''). When a chronological period is followed by an explanatory date range in parentheses, the period and the explanation are annotated separately (e.g., «Πρωτοελλαδικής και Μεσοελλαδικής περιόδου» («3200/3000–1600 π.Χ.») – ``Early Helladic and Middle Helladic periods'' (``3200/3000–1600 BC'').
    \item Do not annotate indefinite periods, such as
\foreignlanguage{greek}{\textit{σε αὐτὴ τὴν περίοδο}}
(this period).
\end{itemize}

\subsection*{LOCATION}
Cities, villages, locations, countries, rivers, seas, etc.
\begin{itemize}
    \item Do not include very general concepts (e.g., οικισμός – settlement, αιγιαλίτιδα ζώνη –  coastal zone). The term settlement is not annotated unless accompanied by a modifier (e.g., Ο «ΟΙΚΙΣΜΟΣ ΤΟΥ ΘΟΡΙΚΟΥ» – THE ``SETTLEMENT OF THORIKOS'').
    \item Annotate museums (e.g. «Αρχαιολογικό Μουσείο Ιωαννίνων» – ``Archaeological Museum of Ioannina'').
    \item Directions are not included in the annotation (e.g., βόρειο τμήμα του τεμένους – northern part of the sanctuary), nor are adjectives denoting origin (e.g., αιγύπτιου «ναοφόρου» – of an Egyptian ``naophoros'').
    \item Pay attention to the meaning of the sentence. For example: ``The scene of the Ascension of Alexander was particularly popular, from as early as the 10th century, in the Byzantine world and beyond'': here, «Βυζαντινό κόσμο» (``Byzantine world'') is tagged as LOCATION.
    \item In the phrase: «χάλκινες κοπὲς Κορίνθου» (``bronze mints of Corinth''), the reference is to Corinthian coinage (ARTEFACT), not to the city of Corinth.
    \item Cities and countries are annotated as separate entities (e.g., «Darmstadt» «Γερμανίας» – ``Darmstadt'' in ``Germany''). To avoid ambiguity arising from toponymic homonymy, villages are annotated together with their province or district as a single entity, e.g., «Ακρωτήρι Θήρας» (``Akrotiri of Thera''), «Ακρωτήρι Κρήτης» (Akrotiri of Crete).
\end{itemize}

\subsection*{CONTEXT}
a) Stratigraphic units of an archaeological site that contain finds; b) Buildings and anthropogenic constructions that are not finds (ARTEFACTS), but may contain finds.
\begin{itemize}
    \item It includes architectural structures and immovable constructions in situ, e.g., temples, wells, walls, etc. (Detached parts of a monument belong to the category ARTEFACT, e.g., τμήμα «επιτύμβιας στήλης» (a fragment of a ``funerary stele'').
    \item Do not annotate modern interventions, such as «ανασκαφικές τομές» (excavation trenches).
    \item Overly general contexts such as κτίριο (building), μνημείο (monument), οικοδόμημα (edifice), οικισμός (settlement) are not tagged, unless accompanied by an adjective or further specification.
    \item Shapes are not annotated, e.g., ημικυκλική «κόγχη» (semicircular ``niche''); ορθογώνιος «λάκκος» (rectangular ``pit''). An exception applies when the shape defines an architectural ground plan, e.g., «κτιρίων ορθογώνιας κάτοψης» (``buildings of rectangular plan''); λείψανα «κυκλικών κατασκευών» (remains of ``circular structures'').
    \item Conventional names such as «βόρεια βασιλική» (``North Basilica'') are included, but not adjectives denoting orientation, e.g., στον νότιο «τοίχο» (in the south ``wall'').
  \item Monuments dedicated to a saint or god are annotated as
\textsc{CONTEXT} (e.g.,
\foreignlanguage{greek}{«ναοῦ τοῦ Ἐπικουρίου Ἀπόλλωνος»}
-- ``temple of Apollo Epikourios''). The name of the saint or god
\textbf{is not} annotated as \textsc{PERSON}.

\item Parts of a city (acropolis, agora, cemetery) belong to this
category. E.g.,
\foreignlanguage{greek}{ὅριζαν τὴ δυτικὴ πλευρὰ τῆς
«ἀγορᾶς» τῆς πόλης}
(they defined the western side of the city's ``agora'').
\end{itemize}

\subsection*{MATERIAL}
Materials from which a find (ARTEFACT) or architectural member (CONTEXT) is made.
\begin{itemize}
    \item Do not annotate adjectives defining materials. E.g., λευκό «μάρμαρο» (white ``marble''); αποκρουσμένο «λίθο» (chipped ``stone'').
    \item Do not annotate very general terms, e.g., αλλόχθονες πρώτες ύλες (allochthonous raw materials).
    \item Older architectural parts are annotated when reused as building materials (spolia), e.g., «αρχαία αρχιτεκτονικά μέλη» χρησιμοποιήθηκαν αυτούσια ή με ελάχιστες απολαξεύσεις (``ancient architectural members'' used intact or with minimal hewing).
\end{itemize}

\subsection*{SPECIES}
Animal and plant species. E.g., «Αγελάδα» προς τα δεξιά, θηλάζει το «μοσχαράκι» της (``Cow'' to the right, suckling her ``calf'').
\begin{itemize}
    \item When a species (e.g., a shell) constitutes the material of an object, it is annotated as MATERIAL; for example, jewelry made of «Spondylus gaederopus».
    \item Mythological creatures such as gryphons are included under SPECIES. Mythological beings that speak or act as persons, such as the Sphinx, are annotated as PERSON.
\end{itemize}

\subsection*{PERSON}
Historical or mythological figures.
\begin{itemize}
    \item Do not annotate individuals living in the modern era.
\end{itemize}

\subsection*{FEATURE}
Stylistic, typological, and iconographic characteristics.
\begin{itemize}
    \item Do not annotate all descriptive adjectives, only terms that indicate \textbf{construction techniques} (e.g., «ισοδομικό σύστημα» – ``isodomic masonry''; «ψηφιδωτό» – ``mosaic''), \textbf{architectural or painting styles} («δικιόνιος σταυροειδής εγγεγραμμένος» ναός – ``two-column cross-in-square'' church; «ερυθρόμορφο» αγγείο – ``red-figure'' vase), \textbf{iconographic themes} (e.g., «Ανάληψη του Αλεξάνδρου» – ``Ascension of Alexander''; «ένθρονη μορφή» – ``enthroned figure''; «Πρόμαχος» – ``Promachos''), and \textbf{artistic trends} (e.g., «αιγυπτιάζοντα» αγάλματα – ``Egyptianizing'' statues).
    \item The term «βυζαντινός» (``Byzantine'') is annotated primarily as PERIOD (not FEATURE).
    \item Annotate established types of decoration («ανάγλυφη διακόσμηση» – ``relief decoration''; «φυτική διακόσμηση» – ``floral decoration''; «ενεπίγραφη διακόσμηση» – ``inscribed decoration'') without including further details (e.g., \foreignlanguage{greek}{«φυτικὴ διακόσμηση» ἀπὸ φύλλο κισσοῦ}
-- ``floral decoration'' of an ivy leaf). Identifiable objects depicted within a decorative or iconographic scene are annotated as ARTEFACT (e.g., holding a «τύμπανο» – ``drum'' with the left hand and a «φιάλη» – ``phiale'' with the right).
    \item This category also includes types of figurines and statues, e.g., «ανθρωπόμορφα και ζωόμορφα» ειδώλια (``anthropomorphic and zoomorphic figurines''); «ιερακόμορφο» ειδώλιο (``falcon-shaped'' figurine); «κούροι» (``kouroi'').
\end{itemize}

\section{Label Descriptions for GLiNER2}
\label{app:gliner2_label_descriptions}

This appendix presents the model-facing label descriptions used as schema input for GLiNER2. Unlike the detailed human annotation guidelines, these descriptions are shorter operational definitions designed to guide the model during zero-shot evaluation and fine-tuning.

\subsection*{\textsc{ARTEFACT}}

Movable archaeological finds of every kind and groups of finds recovered in archaeological contexts. This includes pottery and ceramic assemblages, tools, jewellery, coin types, figurines, seals, inscriptions, clothing items, objects depicted on artefacts or works of art, architectural members when treated as finds, bones, deposited remains, and parts of artefacts such as \foreignlanguage{greek}{λαβές}. Annotate the core artefact noun, not descriptive adjectives unless they form a fixed artefact type or are necessary to identify the object. Examples: \foreignlanguage{greek}{ενώτια}, \foreignlanguage{greek}{αλιευτικά δίχτυα}. Include the full artefact phrase when the modifier is part of the object name or meaning, e.g. \foreignlanguage{greek}{σκύφου μὲ δακτυλιόσχημη βάση}. Do not annotate immovable structures such as tombs, walls, or temples as \textsc{ARTEFACT}. Do not split a complete artefact phrase into \textsc{FEATURE} + \textsc{ARTEFACT} when the whole phrase names the object.

\subsection*{\textsc{PERIOD}}

Archaeological periods, chronological phases, cultural phases, and ancient date ranges, such as \foreignlanguage{greek}{Νεολιθική εποχή}, \foreignlanguage{greek}{Τελική Νεολιθική}, \foreignlanguage{greek}{πρωιμότερη της Πρώιμης Εποχής του Χαλκού}, \foreignlanguage{greek}{παλαιότερες τῆς Νεολιθικῆς περιόδους}, or \foreignlanguage{greek}{φάση Φυλακωπή IV}. Include the full chronological expression, especially when it contains modifiers, centuries, or complex date ranges. For chronological ranges, annotate the entire range as one \textsc{PERIOD} span, including prepositions, conjunctions, and chronological markers such as \foreignlanguage{greek}{από}, \foreignlanguage{greek}{έως}, \foreignlanguage{greek}{μέχρι}, \foreignlanguage{greek}{και μετά}, \foreignlanguage{greek}{αι.}, \foreignlanguage{greek}{π.Χ.}, and \foreignlanguage{greek}{μ.Χ.} Do not annotate the individual dates separately. Examples: \foreignlanguage{greek}{ΥΕ ΙΙΙΒ/Γ}, \foreignlanguage{greek}{από το 3600 ως το 3000 π.Χ.}, \foreignlanguage{greek}{κατὰ τὴν ἀρχαιότερη φάση}, \foreignlanguage{greek}{από τον 8ο αι. π.Χ. μέχρι τον 2ο αι. μ.Χ.} Exclude modern dates, excavation seasons, and modern historical references.

\subsection*{\textsc{LOCATION}}

Named geographical places and place names, including cities, villages, regions, countries, mountains, islands, ancient place names, museums, and named archaeological sites when used primarily as toponyms rather than structures. Include complete place-name expressions, especially when they contain personal-name elements, saints' names, genitives, or regional qualifiers. Examples: \foreignlanguage{greek}{Πλωτινόπολη}, \foreignlanguage{greek}{Ραμνοῦς}, \foreignlanguage{greek}{Ραμνοῦντος}, \foreignlanguage{greek}{Δήλος}, \foreignlanguage{greek}{Θεολόγος Θάσου}, \foreignlanguage{greek}{όρμος του Αγίου Ιωάννη}. Distinguish between a person and a location named after a person, e.g. \foreignlanguage{greek}{Άγιος Ιωάννης} as a site. If a phrase names a geographical place or feature, such as a harbour, village, or hill, annotate the entire name as \textsc{LOCATION}. Annotate place names as \textsc{LOCATION} regardless of capitalisation. Do not annotate generic geographical nouns alone, such as \foreignlanguage{greek}{νησί}, \foreignlanguage{greek}{πλαγιά}, or \foreignlanguage{greek}{θέση}, unless they are part of a named place expression.

\subsection*{\textsc{CONTEXT}}

Immovable archaeological contexts, built spaces, architectural structures, and in situ ancient ruins. This includes temples, sanctuaries, altars, stoas, agoras, cemeteries, deposits, architectural spaces, and structural architectural members when they are part of a building or monument. Prefer the complete meaningful structure span, especially when an adjective or genitive identifies the structure. Examples: \foreignlanguage{greek}{βωμός}, \foreignlanguage{greek}{πηγάδι}, \foreignlanguage{greek}{ελλειψοειδείς οικίες}, \foreignlanguage{greek}{ἀκρόπολη}, \foreignlanguage{greek}{Ιερό του Απόλλωνα}, \foreignlanguage{greek}{Ιερό}, \foreignlanguage{greek}{ἱεροῦ της Ἀφροδίτης Ἡγεμόνης}, \foreignlanguage{greek}{Ιερό του Πανός}, \foreignlanguage{greek}{θεμέλια τοίχου}, \foreignlanguage{greek}{παραστάδες}, \foreignlanguage{greek}{επιστύλιο}, \foreignlanguage{greek}{γείσο}. Distinguish between structural spaces, such as \foreignlanguage{greek}{ιερό} or \foreignlanguage{greek}{ναός}, and functional or abstract expressions, such as \foreignlanguage{greek}{θρησκευτικό κέντρο}. Do not annotate generic functional expressions as \textsc{CONTEXT}. Do not annotate loose fills or surface deposits such as \foreignlanguage{greek}{ἐπιχώσεις} as \textsc{CONTEXT} unless they are explicitly treated as an archaeological layer or deposit. Do not annotate named geographical places as \textsc{CONTEXT}.

\subsection*{\textsc{MATERIAL}}

Specific materials, substances, animal-derived materials, pigments, and material adjectives from which artefacts, structures, or finds are made. Examples: \foreignlanguage{greek}{μάρμαρο}, \foreignlanguage{greek}{λίθος}, \foreignlanguage{greek}{λίθινα}, \foreignlanguage{greek}{πηλός}, \foreignlanguage{greek}{άργιλος}, \foreignlanguage{greek}{χαλκός}, \foreignlanguage{greek}{χρυσός}. Annotate material adjectives separately from artefacts when they simply indicate material, e.g. \foreignlanguage{greek}{πήλινων} + \foreignlanguage{greek}{βαριδίων}. Do not annotate material words when they are part of a \textsc{PERIOD} expression, e.g. \foreignlanguage{greek}{Χαλκού} in \foreignlanguage{greek}{Πρώιμη Εποχή του Χαλκού}. Do not annotate broad generic expressions such as \foreignlanguage{greek}{πρώτες ύλες} unless a specific material is named. If bones, ceramics, or fragments are described as deposited finds rather than as the substance of another object, annotate them as \textsc{ARTEFACT} instead of \textsc{MATERIAL}.

\subsection*{\textsc{SPECIES}}

Animal and plant species, including real, symbolic, and mythological animals when they denote living beings or depicted creatures. Include parenthetical or synonymous species terms when present. Examples: \foreignlanguage{greek}{λιοντάρι}, \foreignlanguage{greek}{λιονταράκι}, \foreignlanguage{greek}{σκύμνος}, \foreignlanguage{greek}{φίδι}, \foreignlanguage{greek}{γρύπας}. If the animal or plant term denotes the material of an object, such as shell or bone, annotate it as \textsc{MATERIAL} instead of \textsc{SPECIES}. Do not annotate personal names, divine figures, or mythological persons as \textsc{SPECIES}.

\subsection*{\textsc{PERSON}}

Historical, mythological, divine, religious, or legendary figures mentioned as persons or named beings. Examples: \foreignlanguage{greek}{Αλέξανδρος}, \foreignlanguage{greek}{Αλέξανδρος ο Μέγας}, \foreignlanguage{greek}{Απόλλων}, \foreignlanguage{greek}{Απόλλωνα}. Include alphabetic numerals, ordinal markers, epithets, and titles when they are part of the personal name, such as \foreignlanguage{greek}{IV}, \foreignlanguage{greek}{Β΄}. Examples: \foreignlanguage{greek}{Λέων ΣΤ΄ ο Σοφός}, \foreignlanguage{greek}{Ιουστίνος Β΄}. Exclude modern persons, such as archaeologists, researchers, authors, excavators, and scholars. Do not annotate personal-name elements as \textsc{PERSON} when they are part of a place name, such as \foreignlanguage{greek}{Άγιος Ιωάννης Θεολόγου}.

\subsection*{\textsc{FEATURE}}

Stylistic, typological, iconographic, decorative, technical, morphological, or formal characteristics of artefacts, figures, or artistic representations. Annotate features when they describe decoration, technique, or iconography, but do not over-annotate ordinary descriptive adjectives. Examples: \foreignlanguage{greek}{διάτρητες}, \foreignlanguage{greek}{εμπίεση}, \foreignlanguage{greek}{ανάγλυφη διακόσμηση}, \foreignlanguage{greek}{ανθρωπόμορφα}, \foreignlanguage{greek}{ζωόμορφα}, \foreignlanguage{greek}{ένθρονη μορφή}, \foreignlanguage{greek}{ερυθρόμορφος}. Do not annotate simple shape or colour adjectives such as \foreignlanguage{greek}{σφαιρικές}, \foreignlanguage{greek}{επιμήκεις}, or \foreignlanguage{greek}{μονόχρωμος}. Do not split a complete artefact expression into \textsc{FEATURE} + \textsc{ARTEFACT} when the modifier is part of the artefact span, e.g. annotate \foreignlanguage{greek}{εγκόλπιος σταυρός} as \textsc{ARTEFACT}, not \foreignlanguage{greek}{εγκόλπιος} as \textsc{FEATURE} + \foreignlanguage{greek}{σταυρός} as \textsc{ARTEFACT}.
\par 
\endgroup

\clearpage
\section{LLM System Prompt}
\label{app:llm_system_prompt}

The following is the system prompt template used for the LLM evaluations.\par

\begin{Verbatim}[
  fontsize=\small,
  breaklines=true,
  frame=single
]
You are an expert Named Entity Recognition (NER) system for Greek 
archaeological texts.

Given a text, extract all named entities and classify each into exactly 
one of the following categories:

[Category definitions dynamically inserted here]

Return a JSON object with keys equal to the entity category names and 
values equal to lists of exact text spans extracted from the input.

Rules:
- Use exact substrings from the source text.
- Do not paraphrase or normalize entity text.
- Each extracted span belongs to exactly one category.
- Return empty lists for categories with no matches.
- Return JSON only; no explanatory text.
\end{Verbatim}



\onecolumn 
\section{Additional Experimental Results}
\label{app:kshot_results}

Table~\ref{tab:app-kshot} reports the full $k \in \{0, 1, 3, 5, 10\}$ few-shot ablation across all eight open-weight LLMs at three-decimal precision. Table~\ref{tab:app-percat-llms} provides per-category Mention-Level Exact Match Precision, Recall, and $F_1$ at $k=5$ across all eight open-weight LLMs.

\begin{table}[H]
\centering
\resizebox{\textwidth}{!}{%
\small
\begin{tabular}{l ccccc ccccc ccccc}
\toprule
 & \multicolumn{5}{c}{\textbf{Exact Micro-$F_1$}} & \multicolumn{5}{c}{\textbf{Exact Macro-$F_1$}} & \multicolumn{5}{c}{\textbf{Token Micro-$F_1$}} \\
\cmidrule(lr){2-6} \cmidrule(lr){7-11} \cmidrule(lr){12-16}
\textbf{Model} & \textbf{0} & \textbf{1} & \textbf{3} & \textbf{5} & \textbf{10} & \textbf{0} & \textbf{1} & \textbf{3} & \textbf{5} & \textbf{10} & \textbf{0} & \textbf{1} & \textbf{3} & \textbf{5} & \textbf{10} \\
\midrule
Gemma 4 31B & 0.627 & 0.626 & \textbf{0.662} & \textbf{0.662} & 0.633 & 0.605 & 0.580 & 0.625 & \textbf{0.632} & 0.591 & 0.774 & 0.761 & 0.778 & \textbf{0.782} & 0.752 \\
Qwen 3.8 27B & 0.563 & 0.605 & 0.613 & \textbf{0.640} & 0.605 & 0.552 & 0.545 & 0.551 & \textbf{0.560} & 0.513 & 0.720 & 0.712 & 0.718 & \textbf{0.740} & 0.729 \\
DeepSeek V4.1 Flash & 0.562 & 0.598 & 0.596 & \textbf{0.621} & 0.604 & 0.523 & 0.574 & 0.571 & \textbf{0.581} & 0.570 & 0.705 & 0.717 & 0.736 & \textbf{0.751} & 0.748 \\
Gemma 4 26B (MoE) & 0.553 & 0.566 & \textbf{0.604} & 0.582 & 0.581 & 0.534 & 0.522 & \textbf{0.559} & 0.550 & 0.523 & 0.718 & 0.725 & \textbf{0.744} & 0.724 & 0.708 \\
Phos-M3-14B & 0.475 & 0.508 & \textbf{0.546} & 0.523 & 0.507 & 0.420 & 0.439 & 0.473 & \textbf{0.502} & 0.454 & 0.611 & 0.604 & \textbf{0.652} & 0.620 & 0.602 \\
Qwen 3 32B & 0.473 & 0.497 & 0.500 & \textbf{0.513} & 0.486 & 0.422 & \textbf{0.464} & 0.448 & 0.451 & 0.426 & 0.574 & 0.573 & 0.578 & \textbf{0.604} & 0.577 \\
Llama 3.1 8B & 0.201 & 0.344 & 0.411 & 0.391 & \textbf{0.418} & 0.240 & 0.338 & \textbf{0.387} & 0.350 & 0.386 & 0.326 & 0.438 & \textbf{0.527} & 0.495 & 0.513 \\
Krikri 8B & 0.166 & 0.087 & 0.277 & \textbf{0.331} & \textbf{0.331} & 0.168 & 0.089 & 0.300 & \textbf{0.333} & 0.308 & 0.249 & 0.177 & 0.429 & \textbf{0.463} & 0.457 \\
\bottomrule
\end{tabular}
}
\caption{Full $k \in \{0, 1, 3, 5, 10\}$ few-shot test-set scores ($N=133$) across all eight open-weight LLMs (three-decimal precision). Bold indicates each model's peak $k$ per metric group.}
\label{tab:app-kshot}
\end{table}

\begin{table}[H]
\centering
\resizebox{\textwidth}{!}{%
\small
\begin{tabular}{lr cccccccc}
\toprule
\textbf{Category} & \textbf{$N$} & \textbf{Gemma 4 31B} & \textbf{Qwen 3.8 27B} & \textbf{DeepSeek V4.1} & \textbf{Gemma 4 26B} & \textbf{Phos-M3-14B} & \textbf{Qwen 3 32B} & \textbf{Llama 3.1 8B} & \textbf{Krikri 8B} \\
\midrule
\textsc{Context} & 251 & 0.67 / 0.69 / 0.68 & 0.71 / 0.73 / 0.72 & 0.70 / 0.67 / 0.68 & 0.71 / 0.59 / 0.65 & 0.67 / 0.51 / 0.58 & 0.66 / 0.55 / 0.60 & 0.54 / 0.38 / 0.44 & 0.41 / 0.29 / 0.34 \\
\textsc{Artefact} & 55 & 0.66 / 0.78 / 0.72 & 0.54 / 0.56 / 0.55 & 0.49 / 0.60 / 0.54 & 0.36 / 0.45 / 0.40 & 0.41 / 0.56 / 0.47 & 0.30 / 0.38 / 0.33 & 0.28 / 0.42 / 0.33 & 0.39 / 0.25 / 0.31 \\
\textsc{Period} & 55 & 0.78 / 0.64 / 0.70 & 0.72 / 0.62 / 0.67 & 0.73 / 0.55 / 0.62 & 0.74 / 0.62 / 0.67 & 0.56 / 0.62 / 0.59 & 0.69 / 0.75 / 0.72 & 0.58 / 0.55 / 0.56 & 0.57 / 0.45 / 0.51 \\
\textsc{Location} & 27 & 0.55 / 0.78 / 0.65 & 0.56 / 0.81 / 0.67 & 0.56 / 0.74 / 0.63 & 0.48 / 0.81 / 0.60 & 0.27 / 0.78 / 0.40 & 0.27 / 0.67 / 0.39 & 0.20 / 0.70 / 0.31 & 0.16 / 0.48 / 0.24 \\
\textsc{Material} & 24 & 0.71 / 0.83 / 0.77 & 0.71 / 0.71 / 0.71 & 0.74 / 0.71 / 0.72 & 0.69 / 0.83 / 0.75 & 0.63 / 0.79 / 0.70 & 0.59 / 0.79 / 0.68 & 0.46 / 0.46 / 0.46 & 0.57 / 0.50 / 0.53 \\
\textsc{Feature} & 32 & 0.43 / 0.41 / 0.42 & 0.24 / 0.28 / 0.26 & 0.29 / 0.44 / 0.35 & 0.28 / 0.28 / 0.28 & 0.25 / 0.41 / 0.31 & 0.15 / 0.28 / 0.20 & 0.07 / 0.06 / 0.06 & 0.12 / 0.22 / 0.15 \\
\textsc{Person} & 9 & 0.25 / 0.78 / 0.38 & 0.22 / 0.89 / 0.36 & 0.32 / 0.89 / 0.47 & 0.24 / 0.89 / 0.37 & 0.23 / 0.67 / 0.34 & 0.23 / 0.67 / 0.34 & 0.13 / 0.44 / 0.21 & 0.18 / 0.78 / 0.30 \\
\textsc{Species} & 6 & 0.60 / 1.00 / 0.75 & 0.60 / 0.50 / 0.55 & 0.50 / 0.83 / 0.62 & 0.56 / 0.83 / 0.67 & 0.50 / 0.83 / 0.62 & 0.27 / 0.50 / 0.35 & 0.31 / 0.67 / 0.42 & 0.25 / 0.33 / 0.29 \\
\bottomrule
\end{tabular}
}
\caption{Per-category Mention-Level Exact Match scores (\textbf{P / R / $F_1$}) at $k=5$ across all eight open-weight LLMs on the test set ($N=459$ gold mentions).}
\label{tab:app-percat-llms}
\end{table}

\end{document}